\documentclass[10pt,twocolumn,letterpaper]{article}
\usepackage[pagenumbers]{cvpr}

\usepackage{currfile} 

\usepackage{caption} 

\usepackage[T1]{fontenc}
\usepackage[utf8]{inputenc}
\usepackage{booktabs,tabularx,multirow,colortbl}
\definecolor{tablegroup}{gray}{0.94}
\definecolor{tabletotal}{RGB}{235,242,248}
\newcommand{\modelOpus}{Claude Opus 4.8}
\newcommand{\modelSonnet}{Claude Sonnet 5}
\newcommand{\modelGPT}{GPT-5.6-Sol}

\newcommand{\modelGeminiFlash}{Gemini 3.5 Flash}
\newcommand{\modelGeminiPro}{Gemini 3.1 Pro}

\newcommand{\modelQwenPlus}{Qwen3.7-Plus}
\newcommand{\modelQwenSFT}{Qwen3.5-9B}

\newcommand{\eat}[1]{}

\usepackage{amsmath,amsfonts,bm}

\def\eqref#1{equation~\ref{#1}}

\def\1{\bm{1}}

\DeclareMathAlphabet{\mathsfit}{\encodingdefault}{\sfdefault}{m}{sl}
\SetMathAlphabet{\mathsfit}{bold}{\encodingdefault}{\sfdefault}{bx}{n}

\usepackage{url}
\usepackage{graphicx}

\definecolor{cvprblue}{rgb}{0.21,0.49,0.74}
\usepackage[pagebackref,breaklinks,colorlinks,allcolors=cvprblue,hypertexnames=false]{hyperref}
\def\confName{CVPR}
\def\confYear{2027}
\title{Code2LiveDeck: Agentic Generation of Dynamic Presentations}
\author{%
\begin{minipage}{0.97\textwidth}
\centering
\large
Ruize Ma\textsuperscript{1,2,*}\quad
Haosheng Zuo\textsuperscript{1,2,*}\quad
Mingyu Pei\textsuperscript{1,2,*}\quad
Yilei Jiang\textsuperscript{3}\quad
Zheng Ma\textsuperscript{2,\textdaggerdbl}\\
Jiatong He\textsuperscript{1,2}\quad
Hao Zheng\textsuperscript{2}\quad
Zongpu Zhang\textsuperscript{5}\quad
Bo Wang\textsuperscript{2}\quad
Yi Feng\textsuperscript{1,\textdagger}\\
Chuanyi Li\textsuperscript{1}\quad
Vincent Ng\textsuperscript{4}\quad
Xin Wang\textsuperscript{2}\quad
Wenxiu Sun\textsuperscript{2}\quad
Xiangyu Yue\textsuperscript{3}\\
Zhen Wu\textsuperscript{1,\textdagger}\quad
Jianbing Zhang\textsuperscript{1}\quad
Xinyu Dai\textsuperscript{1}\quad
Lewei Lu\textsuperscript{2}\\[5pt]
\normalsize
\textsuperscript{1}Nanjing University\quad
\textsuperscript{2}SenseTime\quad
\textsuperscript{3}The Chinese University of Hong Kong\\
\textsuperscript{4}University of Texas at Dallas\quad
\textsuperscript{5}Independent Researcher\\[3pt]
\small\textsuperscript{*}Equal contribution.\quad
\textsuperscript{\textdagger}Corresponding authors.\quad
\textsuperscript{\textdaggerdbl}Project leader.
\end{minipage}%
}
\hypersetup{%
  pdftitle={Code2LiveDeck: Agentic Generation of Dynamic Presentations},
  pdfauthor={Ruize Ma, Haosheng Zuo, Mingyu Pei, Yilei Jiang, Zheng Ma, Jiatong He, Hao Zheng, Zongpu Zhang, Bo Wang, Yi Feng, Chuanyi Li, Vincent Ng, Xin Wang, Wenxiu Sun, Xiangyu Yue, Zhen Wu, Jianbing Zhang, Xinyu Dai, Lewei Lu},
  pdfsubject={arXiv preprint}
}

\begin{document}
\maketitle
\begingroup
\setlength{\parskip}{0pt}
\begin{abstract}
    Existing presentation generation systems focus on static slide appearance, overlooking the animations and interactions of live presentations. While recent \emph{code-to-video} agents use executable programs to create dynamic visuals, they produce non-interactive videos rather than decks that speakers and audiences can control live. We introduce \textbf{Code2LiveDeck} for \emph{live HTML presentation generation}, transforming natural language requests into self-contained, browser-executable decks satisfying both visual and runtime behavioral requirements. However, frontier models often omit requested runtime behaviors in their initial outputs, while authoring trajectories that capture inspection and revision with browser feedback remain scarce. We propose \textbf{LiveDeck}, an agentic framework that collects complete authoring trajectories with browser feedback to build \textbf{LiveDeck-SFT-8k}. These trajectories enable supervised fine-tuning of a compact 9B open-weight model to learn generation, revision, and progression. To reduce repeated inspection and revision in code-driven visual authoring, we further employ on-policy self-distillation (OPSD) to distill stage-end revision knowledge into earlier authoring decisions. We also introduce \textbf{LiveDeckBench}, which evaluates runtime animations and user-triggered interactions through live browser execution and multiplicatively combines static and dynamic quality. Experiments reveal a substantial gap between static appearance and runtime behavior across leading LLMs. With OPSD, our 9B model uses 16.1\% fewer authoring turns than SFT and also improves its Total score from 50.3 to 54.5. The project page is available at {\urlstyle{same}\url{https://ruize-ma.github.io/Code2LiveDeck/}}.
    \end{abstract}
\endgroup
    
    \section{Introduction}
    \label{sec:intro}
    
\begin{figure*}[t]
    \centering
    \includegraphics[width=\textwidth]{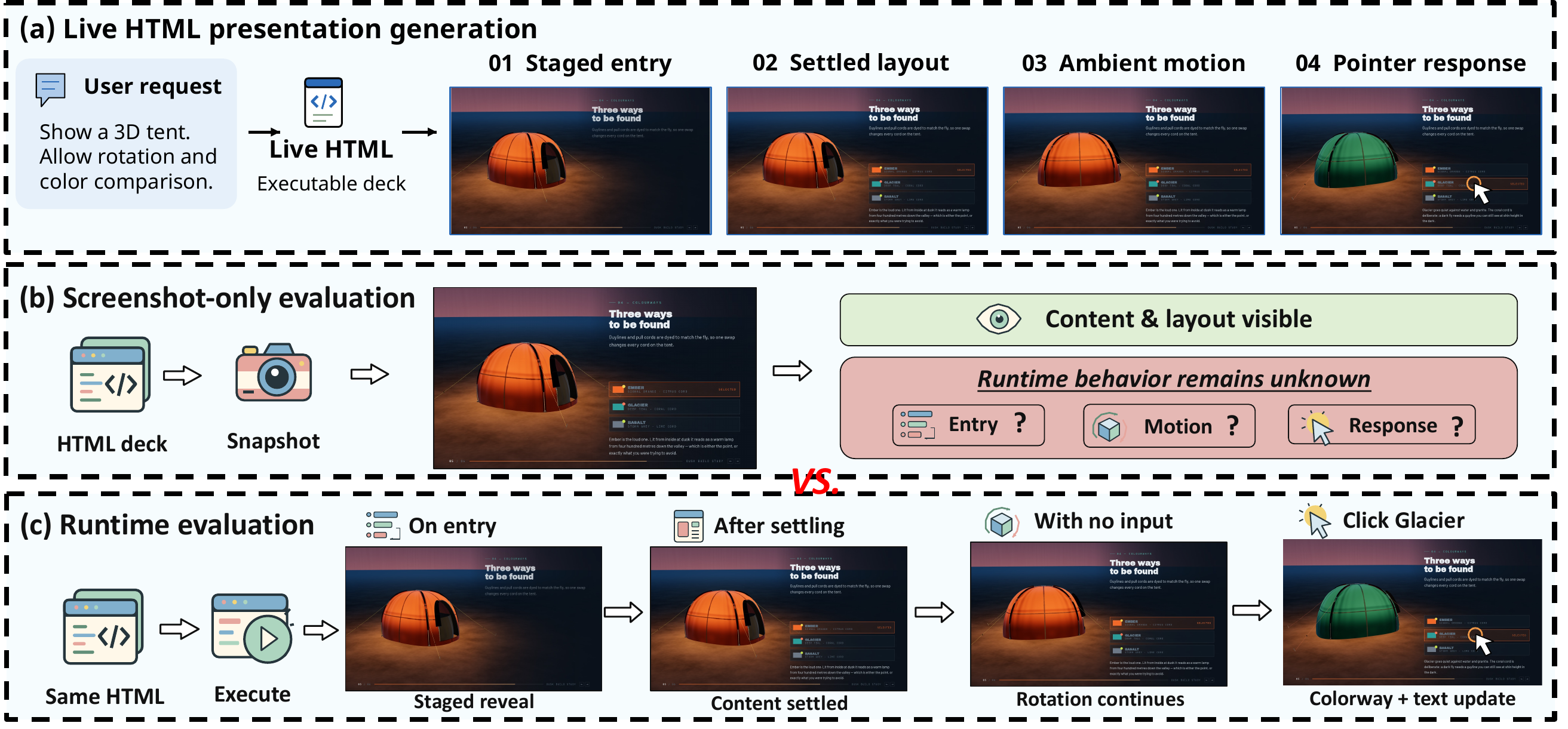}
    \caption{The appearance--behavior gap in dynamic HTML presentation generation. (a) Generating presentations with content-grounded runtime behaviors. (b) Static evaluation captures content and layout but cannot verify dynamic correctness. (c) Browser execution reveals staged entry, continuous rotation, and click-triggered updates to color and text that remain unobserved in static screenshots.}
    \label{fig:motivation}
    \end{figure*}

    Automated presentation generation has attracted increasing attention, with existing approaches producing slides through image synthesis, structured PowerPoint elements, or browser-rendered HTML~\cite{pptagent2025,autopresent2025,deeppresenter2026,sliderl2026,aeslides2026}. Despite their different output formats, these methods primarily focus on static presentation artifacts, emphasizing content accuracy, visual quality, and layout coherence. In a related line of work, recent \emph{code-to-video} agents write executable programs (e.g., in Manim, Remotion, or web graphics stacks) to generate dynamic visuals with precise typography and timing, yet produce non-interactive videos with fixed playback~\cite{ku2025theoremexplainagent,chen2026code2video,chen2026code2videocompass,diao2026vibevideobench}. Effective live talks, lectures, and briefings, however, communicate information progressively under the speaker's pacing and often invite real-time audience exploration rather than static display or non-interactive video playback~\cite{segel2010narrative}. HTML-based presentations enable richer forms of expression through staged content reveals (\emph{entry}), continuous animations (\emph{ambient}), and user-triggered state changes (\emph{interaction}). Such behaviors can serve communicative purposes, such as illustrating processes, directing attention, and enabling comparisons, rather than merely adding visual decoration~\cite{heer2007animated}. This motivates \emph{live HTML presentation generation} (\textbf{Code2LiveDeck}), which requires models to produce both visually coherent slides and content-grounded runtime behaviors, as illustrated in Figure~\ref{fig:motivation}(a).
    
    A fundamental challenge is that visual correctness does not guarantee behavioral correctness. As illustrated in Figure~\ref{fig:motivation}(b--c), consider a presentation featuring a 3D tent that should rotate continuously and allow users to compare color options. A generated slide may display the tent and its controls correctly in a settled screenshot, yet leave the tent static or its color and accompanying description unchanged when clicked. Conversely, a fully functional presentation may appear identical in that screenshot. This \emph{appearance--behavior gap} distinguishes dynamic presentation authoring from both static slide generation and code-to-video: correctness depends not only on what a slide displays or animates, but also on how its runtime state responds to live user actions. Consequently, neither learning from final visual artifacts nor evaluating settled screenshots alone can adequately capture dynamic presentation quality.
    
    Bridging this gap presents two challenges. \textbf{First, training data containing authoring trajectories with browser feedback are scarce.} Existing presentation datasets largely contain static artifacts~\cite{fu2022doc2ppt,sun2021d2s}, while even frontier models frequently produce HTML with incomplete animations or incorrect interactions. Their raw generations are therefore unreliable training targets. Although browser-guided agents can improve outputs iteratively, as also observed in recent code-to-video pipelines~\cite{chen2026code2video,diao2026vibevideobench,shen2026codereel}, such inspection and revision loops are costly, and direct imitation of raw trajectories tends to reproduce repeated edits. \textbf{Second, assessing dynamic correctness requires browser execution.} Unlike static screenshot or video evaluation, verifying entry animations, ambient motion, and user interactions requires active browser execution and distinct runtime observations. In particular, detecting visual changes after a click is insufficient without verifying that the intended action triggered the expected, synchronized state updates. These challenges call for a framework that learns from browser feedback and evaluates presentations against explicit behavioral requirements.
    
    To this end, we introduce \textbf{LiveDeck}, an agentic framework for dynamic HTML presentation generation with browser feedback. We first synthesize realistic requests grounded in presentation scenarios and communicative intents, ensuring that dynamic requirements are tied to meaningful content. Frontier models generate, execute, inspect, and revise decks, and we collect their complete authoring trajectories as \textbf{LiveDeck-SFT-8k}. Rather than relying solely on proprietary frontier agents, these trajectories enable supervised fine-tuning of a compact 9B open-weight model to learn three complementary capabilities: \emph{generation}, \emph{revision}, and \emph{progression}. To shorten iterative inspection and revision at the policy level, we further employ \emph{on-policy self-distillation} (OPSD), which uses stage-end revised HTML as hindsight context to improve earlier authoring decisions. We additionally introduce \textbf{LiveDeckBench}, which evaluates static appearance and runtime behaviors against predefined requirements using evidence collected during browser execution.

    Experiments reveal a pronounced appearance--behavior gap across leading models, particularly for interactive behaviors. Trajectory SFT improves Qwen3.5-9B from 13.4 to 50.3 on LiveDeckBench. OPSD then reduces mean authoring turns from 116.5 to 97.8 (16.1\%), while also raising Total to 54.5. These results show the benefits of learning from authoring trajectories with browser feedback, while highlighting the remaining challenges in reliable behavioral generation.
    
    Our contributions are threefold:
    
    (1) We formulate \emph{live HTML presentation generation} (Code2LiveDeck) and construct LiveDeck-SFT-8k from complete browser-feedback authoring trajectories.
    
    (2) We train a compact open-weight 9B agent via trajectory SFT to learn generation, revision, and progression, and apply stage-local OPSD with revised HTML to reduce authoring turns while improving deck quality.
    
    (3) We introduce LiveDeckBench, a requirement-grounded benchmark for evaluating visual and behavioral correctness through browser execution, revealing the appearance--behavior gap and demonstrating the effectiveness of our approach.
    
    \section{Problem Formulation}
    \label{sec:task}
    
    We study live HTML presentation generation, which transforms a text request (e.g., ``Show a 3D tent. Allow rotation and color comparison'') into a self-contained, browser-executable deck. The output is a deck \(D=(H,J,A)\), where \(H\) contains the HTML and CSS, \(J\) contains the JavaScript code, and \(A\) contains local assets such as images.
    
    The deck includes all necessary content, navigation, and scripts, and is evaluated through browser execution rather than source inspection or static rendering.
    
    We characterize the dynamic behavior of a live presentation along three complementary dimensions: entry, ambient, and interaction. Entry captures how content appears when a page is opened (e.g., staggered text reveals or animated charts). Ambient describes autonomous behavior after entry animations complete (e.g., continuous object rotation or drifting backgrounds). Interaction captures responses to user actions, such as clicking, hovering, or dragging.
    
    Let $\mathcal{E}(D,i,\pi)$ denote the recorded execution of page $i$ in deck $D$ under observation setting $\pi$. We define:
    \begin{equation}
        O_i^k=\mathcal{E}(D,i,\pi_k)
    \end{equation}
    Here, \(k\in\{\mathrm{ent},\mathrm{amb},\mathrm{int}\}\) denotes entry, ambient, and interaction, respectively. For interaction, $\pi_{\mathrm{int}}$ additionally specifies a user action $u$. Unlike static screenshots, these observations capture temporal behavior and interactive responses.

    \begin{figure*}[t]
    \centering
    \includegraphics[width=\textwidth]{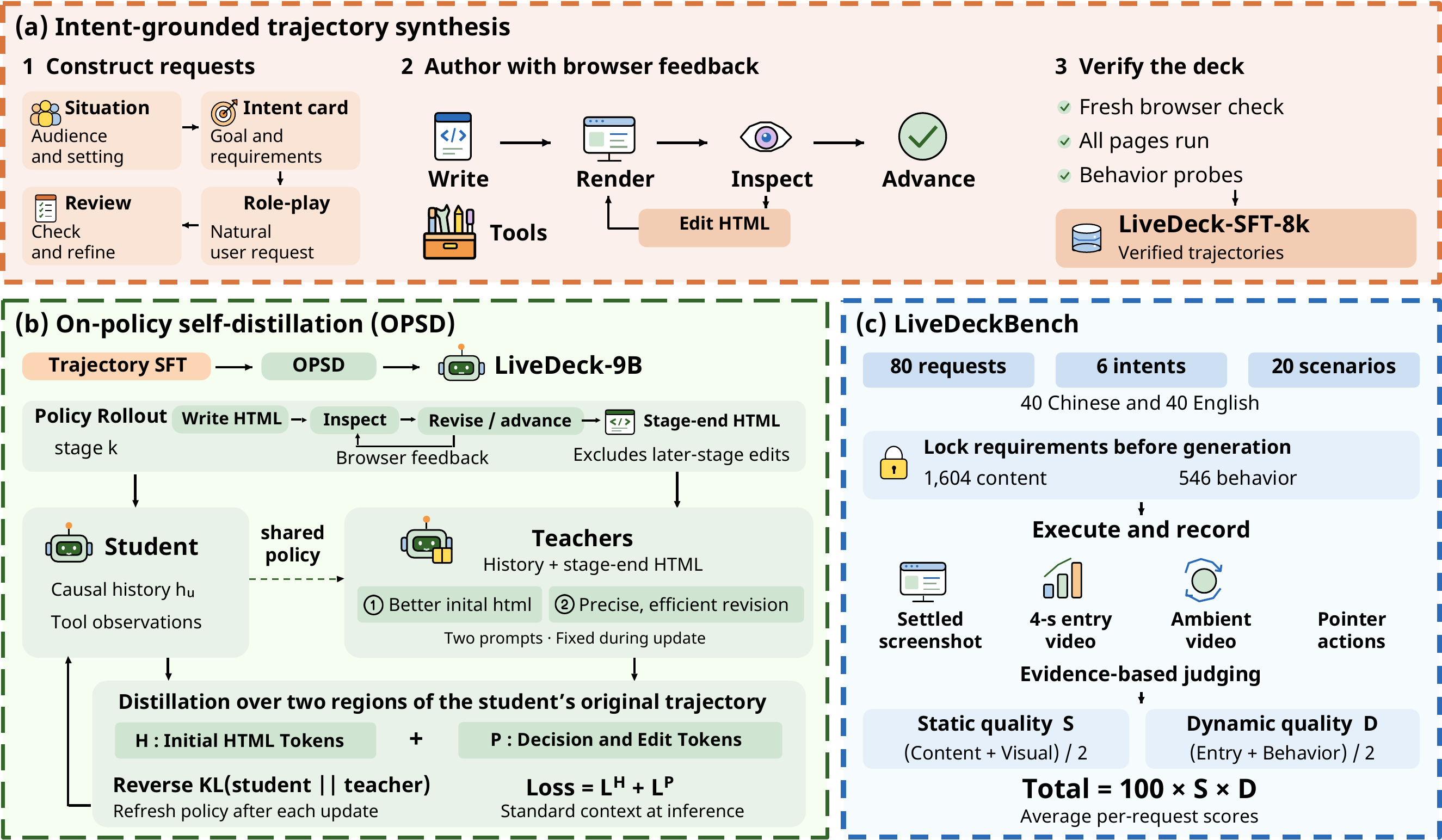}
    \caption{Overview of LiveDeck. (a) LiveDeck collects authoring trajectories with browser feedback to form LiveDeck-SFT-8k. (b) Trajectory SFT transfers authoring capabilities, while OPSD uses revised HTML as teacher context to supervise initial generation and subsequent inspection, revision, and progression decisions. (c) LiveDeckBench evaluates browser execution against predefined requirements, combining static and dynamic quality multiplicatively.}
    \label{fig:main-figure}
    \end{figure*}
    
    \section{LiveDeck} 
    \label{sec:method}

    To address the shortage of training trajectories with browser feedback, \textbf{LiveDeck} combines request synthesis, trajectory collection, and model training (Figure~\ref{fig:main-figure}). We derive behavioral requirements from communication intent and collect complete trajectories as frontier agents generate, inspect, and revise decks, forming \textbf{LiveDeck-SFT-8k}. Supervised fine tuning (SFT) transfers these authoring skills to a compact 9B model. To reduce repeated inspection and revision learned through imitation, OPSD uses the HTML at the end of each authoring stage to guide initial generation and subsequent inspection, revision, and progression decisions.

    \subsection{Intent-Driven Query Synthesis}
    \label{sec:method-query}
    
    Trajectory synthesis requires diverse and realistic requests~\cite{wang2023selfinstruct,xu2024wizardlm,xu2025magpie,mitra2024agentinstruct}. Given only a topic, a model tends to ask vaguely for animation or to add effects unrelated to the content, whereas real behavioral needs follow from what the speaker wants the audience to understand. For example, a geography teacher explaining why typhoon names are reused wants students to see that 140 names, used at about 26 per year, repeat every five years or so. This calls for a slider that moves a pointer along the name list until it returns to the first name. We therefore first decide who speaks, where, and why, and derive behavioral requirements from this purpose in four stages. The last three stages are carried out by a frontier LLM prompted separately as a planner, a writer, and a reviewer.

    \paragraph{Context Sampling.}
    We sample one of 20 scenarios under six communication intents (e.g., classroom teaching, internal reporting, and investor pitching), each fixing the speaker and the audience, together with a topic, a language, a level of detail, and the required behavior types (entry, ambient, or interaction with a click, hover, or drag). Sampling by scenario rather than by topic alone diversifies the purposes of requests, not only their subjects~\cite{chan2024personahub}.

    \paragraph{Intent Planning.}
    A planner turns these conditions into an intent card that states the speaker, the audience, the expected change in the audience, and the facts to be used. The card also grounds each required behavior in a content object and states what it helps the audience understand. In the example, dragging the slider advances a pointer around the 140 names, showing that reuse follows from a finite list rather than coincidence. Behaviors whose purpose cannot be stated are replaced.

    \paragraph{Request Writing.}
    A writer, taking the speaker's perspective, turns the intent card into a natural language request that states what the audience should see and do, leaving implementations such as CSS animations or JavaScript to the downstream agent.

    \paragraph{Quality Review.}
    Rule-based checks flag technical terms, excessive length, and missing facts. An independent reviewer then checks whether each request is realistic, natural, faithful to its intent card, and concrete about every required behavior. Fixable requests are revised up to twice and the others are discarded. We then remove near duplicates and balance scenarios, languages, and behavior types.
    
    Removing the intent card for the same 30 sampled conditions, so that the writer sees only the scenario and topic, lowers the share of first drafts passing review from 69\% to 47\%. The reviewer flags missing required behavior 10 times and finds interaction in 17 requests although only 7 ask for it. The intent card thus keeps behavioral requirements from being either omitted or excessive. Further details are provided in Appendix~\ref{app:query-synthesis}.
    
    \subsection{Trajectory Synthesis with Browser Feedback}
    \label{sec:method-agent}
    
    Given a synthesized request, an agent driven by a proprietary teacher model plans the page sequence and builds the deck page by page using the tools in Appendix~\ref{app:task-learning}. After each page, it renders the result, inspects screenshots and runtime errors, and fixes problems it finds. The agent is instructed to list each requested interaction and its expected response, test each item in the browser, and repair detected problems before repeating the checks. It reviews the whole deck after completing all pages. At inference, the trained model follows the same authoring workflow.
    
    LiveDeck-SFT-8k includes only trajectories that complete naturally and whose final decks render in a fresh browser session without layout problems flagged by \modelGeminiFlash{}. Each example includes the request, final deck, and complete sequence of model actions and observations. These trajectories record generation, revision, and progression decisions together with the browser feedback that informs them.
    
    \subsection{Trajectory-Based Supervised Fine-Tuning}
    \label{sec:method-sft}
    
    We train the 9B model to imitate recorded authoring decisions using the preceding context, including browser feedback~\cite{zeng2024agenttuning,chen2023fireact}.
    
    Specifically, trajectory-based SFT learns three complementary capabilities: \textbf{(i) Generation}, which translates communication intent into coherent pages and executable HTML; \textbf{(ii) Revision}, which uses browser feedback to identify and correct visual or behavioral issues; and \textbf{(iii) Progression}, which determines whether to inspect, revise, or advance based on the current authoring state.
    
    We construct the SFT dataset as
    \begin{equation}
    \mathcal{D}_{\mathrm{SFT}}
    =\{(q^{(n)},\tau^{(n)},D^{(n)})\}_{n=1}^{N},
    \end{equation}
    where $q^{(n)}$ denotes the request, $\tau^{(n)}$ the complete authoring trajectory, and $D^{(n)}$ the final HTML deck.
    
    We optimize the 9B model through token-level supervised fine-tuning:
    \begin{equation}
    \mathcal{L}_{\mathrm{SFT}}
    =-\mathbb{E}_{\mathcal{D}_{\mathrm{SFT}}}
    \sum_{u\in\mathcal{I}(\tau)}
    \log\pi_\theta(y_u\mid x_{<u}),
    \end{equation}
    where $\mathcal{I}(\tau)$ indexes assistant-generated tokens and $x_{<u}$ denotes the preceding causal context, including tool results and browser feedback. Only assistant-generated tokens contribute to the training objective.
    
    However, SFT imitates the recorded process without explicitly using the results of later revisions to guide earlier decisions.
    
    \subsection{On-Policy Self-Distillation}
    \label{sec:method-opsd}
    We organize each trajectory into stages for the initial deck structure and for the creation and refinement of each page. This follows the natural structure of a presentation and keeps the page's implementation, browser feedback, and revisions together. A stage begins with its first successful HTML generation and includes subsequent browser inspections, any revisions, and the decision to move on.
    
    Completing a page may require several rounds of inspection and revision. SFT can learn how to respond to browser feedback from these trajectories, but it may also reproduce repeated inspection and revision. In particular, it does not explicitly use the results of later revisions to improve earlier decisions for the same page. We therefore apply OPSD, giving the teacher the full HTML at the end of each stage as additional context. The teacher uses this context to supervise initial HTML generation and subsequent inspection, revision, and progression decisions, with the goal of reducing authoring turns while preserving final quality.

    \paragraph{On-Policy Trajectory Collection.}
    Starting from the SFT model, we collect fresh trajectories with the current policy $\pi_{\bar\theta}$~\cite{ross2011dagger,agarwal2024gkd}, retaining those that complete naturally and produce a renderable deck. We then programmatically segment each retained trajectory into authoring stages defined above. For each stage $k$, we replay the recorded file changes to reconstruct $\bar D_k$, the full HTML at the end of the stage. The teacher receives this HTML as additional hindsight context when supervising initial generation and subsequent authoring decisions within the same stage. 

    \paragraph{Stage-End HTML as Hindsight}
    We use the stage-end HTML rather than the final deck because later stages may change the implementation dependencies of earlier pages. From our observation, a page may initially reveal a panel through a self-contained click handler. A later stage may introduce a shared reveal() function and refactor the earlier page to call it. Although this call is valid in the final deck, using it in an earlier local edit without adding the function definition would leave an undefined reference. Conditioning the teacher on the final HTML may therefore favor code that assumes dependencies introduced only in later stages. The stage-end HTML excludes such subsequent changes while retaining the current stage's revision outcomes, keeping hindsight aligned with the authoring task being supervised. Stages requiring no edits remain eligible, since inspection and progression decisions still provide opportunities for supervision.

    \paragraph{Supervision from Revised HTML.}
    We use the current rollout policy $\pi_{\bar\theta}$ as the teacher, conditioned on the additional hindsight context. At token position \(u\), the student conditions on the causal history \(h_u\), which contains the request and preceding model outputs and tool observations. The teacher additionally receives the HTML at the end of the stage \(\bar D_k\), together with a prompt \(\eta_{k,u}\) for either initial generation or process supervision:
    \begin{equation}
    \begin{aligned}
    p_{\theta,u} &= \pi_\theta(\cdot \mid h_u),\\
    t_{k,u} &= \pi_{\bar\theta}(\cdot \mid h_u,\bar D_k,\eta_{k,u}).
    \end{aligned}
    \end{equation}
    For initial generation, the prompt guides the teacher to incorporate useful revisions while respecting the current code and tool constraints. For process supervision, it guides inspection, repair, verification, and progression using the current history and the HTML at the end of the stage.

    \paragraph{Distillation Objective.}
    Let $\mathcal M_k$ contain two disjoint token regions: the first successful HTML payload for stage $k$, and subsequent process tokens covering analysis, tool selection, inspection, progression, and successful edit arguments. Progression decisions in the response that starts the next stage are assigned to the stage being concluded. Stages requiring no revision still contribute inspection and progression decisions. Edit-call supervision is restricted to successfully applied edits; other authoring decisions remain eligible. 
    
    At each supervised position, we select the top-64 tokens under the rollout policy conditioned on $h_u$. We retain the student and teacher probabilities on this shared set and aggregate each distribution's remaining probability mass into one additional outcome, obtaining \(\tilde{p}_{\theta,u}\) and \(\tilde{t}_{k,u}\). We then minimize the weighted reverse-KL objective~\cite{gu2024minillm}:
    
    \begin{equation}
    \label{eq:opsd}
    \begin{aligned}
    \mathcal L_{\mathrm{OPSD}}
    &=\frac{1}{W_{\mathcal B}}
    \sum_{\tau\in\mathcal B}\sum_k
    \sum_{u\in\mathcal M_k} w_{k,u}
    D_{\mathrm{KL}}\!\left(
    \tilde p_{\theta,u}\,\middle\|\,\tilde t_{k,u}
    \right).
    \end{aligned}
    \end{equation}

    Here, $\mathcal B$ is the batch of retained trajectories, $w_{k,u}$ is the loss weight for token position $u$, and $W_{\mathcal B}$ sums the actual weights over the batch. Each nonempty supervision branch has total weight one per trajectory. Initial generation weights are shared equally across stages and then across their HTML tokens. Process weights balance control tokens and successful edit payloads to prevent lengthy edits from dominating the loss. The two branches use equal coefficients. Further details are provided in Appendix~\ref{app:opsd}.
    
    \paragraph{Iterative Policy Refinement.}
    Within each iteration, the collected trajectories and teacher distributions remain fixed, with gradients flowing only through the student policy. The updated model then generates fresh on-policy trajectories for the next iteration. These updates rely solely on distillation, without task rewards.
    
    At inference, the model follows the same authoring workflow using only its causal history and tools. By transferring hindsight knowledge into earlier decisions, OPSD aims to improve generation and revision while reducing authoring turns.

    \section{LiveDeckBench}
    \label{sec:bench}
    
    LiveDeckBench evaluates whether a generated deck delivers the content, visual quality, and runtime behavior that its request calls for. Scoring requirements are fixed from each request before generation, every deck is executed in a browser, and each requirement is judged against the execution evidence recorded for it.
    
    \subsection{Benchmark Requests}
    \label{sec:bench-queries}
    
    LiveDeckBench contains 80 requests from 20 scenarios, such as classroom teaching, investor pitches, and venue navigation, spanning six presentation intents: explain, report, persuade, guide, narrate, and convene. Each scenario contributes four requests, two in English and two in Chinese.
    
    Each request states the speaker, audience, occasion, and goal, then gives a page-level outline with visual direction; most requests target 8--10 pages. Animations and interactions are requested only where they serve the presentation's purpose. For example, a Kilimanjaro pre-climb briefing that explains daily altitude gains and why the route climbs high and sleeps low asks for a Next control that advances an altitude marker.
    
    The benchmark requests are written from topic cards proposed by frontier models, each built on facts that can be checked against sources. This construction is separate from that of the training requests in Section~\ref{sec:method-query}. A human author reviewed all 80 final requests for readability and overly specialized content, and Appendix~\ref{app:bench-details} gives the full procedure and an annotated request.
    
    \subsection{Requirement-Grounded Evaluation}
    \label{sec:bench-anchors}
    
    Instruction following benchmarks also assess outputs against individual requirements~\cite{zhou2023ifeval,qin2024infobench}.
    Before any deck is generated, \modelOpus{} compiles each request into scoring requirements of three kinds. Content requirements specify the facts, values, and relationships a page must present, each tied to an exact span of the request. Behavior requirements specify a trigger, the expected resulting state, and its completion condition, while entry requirements, applied to every page, ask for progressive content appearance.
    
    The benchmark contains 1,604 content requirements and 546 behavior requirements. All requirements are fixed before generation, so every model is scored against identical criteria.
    
    \subsection{Execution-Based Evidence Capture}
    \label{sec:bench-execution}
    
    Each deck is executed in headless Chromium, and evidence is collected to match what each dimension evaluates. Content and Visual are judged on a settled screenshot of each page, and Entry on the entry recording and terminal screenshot of each page.
    
    For Behavior, the evaluator performs the requested clicks, hovers, and drags and records the page before, during, and after each action, while continuous motion is judged from a recording of the running page. Appendix~\ref{app:bench-details} describes the capture settings, how interaction targets are located, and how responses are separated from motion that occurs without input.
    
    \subsection{Evaluation and Scoring}
    \label{sec:bench-scoring}
    
    A \modelGeminiFlash{} judge makes a binary decision on each criterion against its evidence~\cite{zheng2023mtbench,liu2023geval}. Human evaluation shows strong agreement with our automated judgments, providing direct evidence for the reliability of our scoring. The protocol and detailed results are provided in Appendix~\ref{app:human-agreement}. Content checks that requested facts, values, and relationships are correct, and Visual checks page layout, readability, and finish together with deck-level audience fit and coherence.
    
    Entry checks that content appears progressively and ends in a readable state. Behavior checks that requested animations and interactions trigger and produce the expected, synchronized changes, and unrequested behavior does not contribute to the score.
    
    Criterion decisions are aggregated into Content ($C$), Visual ($V$), Entry ($E$), and Behavior ($B$) scores in $[0,1]$ (Appendix~\ref{app:bench-details}). We define static and dynamic quality as
    \begin{equation}
    \label{eq:quality}
    S_{\mathrm{static}}=\frac{C+V}{2},
    \qquad
    S_{\mathrm{dynamic}}=\frac{B+E}{2}.
    \end{equation}
    The Total score of a deck is
    \begin{equation}
    \label{eq:total}
    \mathrm{Total}=100\,S_{\mathrm{static}}S_{\mathrm{dynamic}}.
    \end{equation}
    
    This multiplicative aggregation penalizes weakness in either visual appearance or runtime behavior. The benchmark score is the mean Total over all 80 requests.

    \section{Evaluation}
\label{sec:experiments}

We evaluate deck quality on LiveDeckBench and examine whether OPSD reduces authoring turns while preserving final quality.

\subsection{Experimental Setup}
\label{sec:exp-setup}

All models in Table~\ref{tab:main-results} receive the same 80 requests and follow an authoring workflow that includes writing, rendering, inspection, and revision. Every model in Table~\ref{tab:main-results} uses thinking, with high reasoning effort where configurable. Scores range from 0 to 100 and are averaged over requests as defined in Section~\ref{sec:bench-scoring}. Turns counts model responses in the authoring trajectory used to produce each evaluated deck.

We train \modelQwenSFT{} with trajectory SFT on LiveDeck-SFT-8k, then apply OPSD using 828 training requests, a batch size of 32, and a learning rate of $10^{-6}$. We report the main OPSD model and all OPSD supervision ablations after 30 updates. The variants use the same SFT initialization and training hyperparameters. Generation settings are given in Appendix~\ref{app:experimental-protocol}.

\subsection{Main Results}
\label{sec:exp-main}

\begin{table*}[t]
\centering
\small
\setlength{\tabcolsep}{4pt}
\renewcommand{\arraystretch}{1.14}
\begin{tabular*}{\textwidth}{@{\extracolsep{\fill}}lrrrrr>{\columncolor{tabletotal}[\tabcolsep][0pt]}c@{}}
\toprule
\multirow{2}{*}{\textbf{Model}}
& \multicolumn{2}{c}{\textbf{Static} $\uparrow$}
& \multicolumn{2}{c}{\textbf{Dynamic} $\uparrow$}
& \multirow{2}{*}{\textbf{Turns}}
& \multicolumn{1}{c}{\multirow{2}{*}{\textbf{Total} $\uparrow$}} \\
\cmidrule(lr){2-3}\cmidrule(lr){4-5}
& Content & Visual & Entry & Behavior
& & \multicolumn{1}{c}{} \\
\midrule
\rowcolor{tablegroup}
\multicolumn{7}{l}{\textit{Proprietary models}} \\
Claude Opus 4.8 & 97.4 & 93.8 & \textbf{84.7} & 66.5 & 87.6 & \textbf{72.7} \\
Claude Sonnet 5 & 97.5 & \textbf{96.5} & 81.6 & 64.7 & 111.3 & 70.9 \\
GPT-5.6 Sol & \textbf{98.8} & 94.5 & 75.8 & \textbf{67.3} & 57.6 & 69.2 \\
Gemini 3.5 Flash & 93.7 & 83.3 & 79.9 & 56.6 & 62.9 & 61.0 \\
Qwen3.7 Plus & 86.8 & 79.4 & 77.9 & 44.8 & 63.8 & 53.2 \\
\midrule
\rowcolor{tablegroup}
\multicolumn{7}{l}{\textit{Open weight models}} \\
DeepSeek V4.1 Flash & \textbf{99.2} & \textbf{84.2} & 84.4 & \textbf{66.2} & 175.8 & \textbf{69.2} \\
Qwen3.6 27B & 91.9 & 82.0 & 82.4 & 54.8 & 81.6 & 60.9 \\
Qwen3.5 397B-A17B & 84.4 & 70.5 & \textbf{87.7} & 45.5 & 63.8 & 51.9 \\
Qwen3.5 122B-A10B & 85.9 & 65.6 & 85.6 & 38.3 & 70.2 & 48.3 \\
Qwen3.5 27B & 79.6 & 56.1 & 84.0 & 35.7 & 71.5 & 42.8 \\
Qwen3.5 35B-A3B & 70.2 & 51.8 & 71.8 & 27.8 & 51.5 & 33.1 \\
Qwen3.5 9B & 48.6 & 28.5 & 35.8 & 11.2 & 43.2 & 13.4 \\
\midrule
\rowcolor{tablegroup}
\multicolumn{7}{l}{\textit{Ours (\modelQwenSFT{})}} \\
+ SFT & 91.1 & 80.9 & 89.2 & 25.0 & 116.5 & 50.3 \\
+ SFT + OPSD & \textbf{95.2} & \textbf{82.0} & \textbf{95.2} & \textbf{27.6} & 97.8 & \textbf{54.5} \\
\bottomrule
\end{tabular*}

\caption{LiveDeckBench results on 80 requests. Higher quality scores are better. Turns is the mean number of model responses in the authoring trajectory used to produce each evaluated deck. Bold marks the highest quality score within each model group.}
\label{tab:main-results}

\end{table*}

SFT on LiveDeck-SFT-8k provides the main quality gain, raising the 9B model's Total from 13.4 to 50.3. Later SFT checkpoints achieve lower Total than the checkpoint used to initialize OPSD, indicating that extending the same SFT training does not improve quality under the tested settings. These results suggest that the quality gains from OPSD cannot be explained by simply extending the original SFT training. Full OPSD reduces mean authoring turns from 116.5 to 97.8, a reduction of 16.1\%. Although OPSD aims to shorten authoring while preserving final quality, it also improves all four quality dimensions, raising Total from 50.3 to 54.5. Our 9B model achieves a higher Total than Qwen3.5-397B-A17B (54.5 versus 51.9), a model in the same family with about 44 times as many total parameters. Its Total also exceeds that of \modelQwenPlus{} (53.2).

The external models expose the appearance--behavior gap motivating LiveDeckBench. \modelOpus{}, \modelSonnet{}, and \modelGPT{} all achieve static quality above 95, yet their Total ranking follows their dynamic quality. Across all twelve external models, Behavior is lower than Entry. Well staged entrances therefore do not establish that the requested animations and interactions work, motivating evaluation against explicit behavioral requirements.

\subsection{Ablation Studies}
\label{sec:exp-ablation}

\paragraph{Training on final HTML.}
We train the 9B model to generate each deck in one response using the final HTML extracted from the same training trajectories. It achieves Content, Visual, Entry, and Behavior scores of 5.2, 4.7, 3.1, and 2.5, respectively, far below trajectory SFT (Table~\ref{tab:main-results}). Generated outputs include incomplete HTML, blank pages, and extensive repetition. The large performance gap suggests that directly generating a complete HTML deck in one response is too difficult for the 9B model under this setting. Trajectory supervision breaks this task into page construction, inspection, and repair, allowing the model to correct intermediate results using browser feedback.

\paragraph{OPSD supervision targets.}
We remove three parts of supervision to examine initial implementation and subsequent authoring decisions. Removing initial generation supervision retains only process supervision. Removing process supervision retains only the initial HTML target. Removing decision supervision retains the initial HTML and subsequent edit payloads, without directly supervising reasoning, tool selection, or progression.

\begin{table}[t]
\centering
\small
\setlength{\tabcolsep}{3pt}
\begin{tabular*}{\columnwidth}{@{\extracolsep{\fill}}lrrr@{}}
\toprule
Supervision & Behavior $\uparrow$ & Turns $\downarrow$ & Total $\uparrow$ \\
\midrule
Initial generation only & 26.41 & 100.08 & 54.14 \\
Process only & 26.17 & 98.85 & 53.38 \\
Initial HTML and edits only & 26.13 & 106.43 & 53.95 \\
\midrule
Full OPSD & \textbf{27.60} & \textbf{97.79} & \textbf{54.50} \\
\bottomrule
\end{tabular*}

\caption{Supervision targets under the same training budget on all 80 requests. Higher quality and fewer turns are better. All variants retain the complete authoring workflow.}
\label{tab:opsd-components}

\end{table}

Removing process supervision produces longer trajectories. Removing decision supervision adds 8.64 turns despite retaining supervision on initial HTML and subsequent edits. Removing initial generation supervision lowers Total by 1.12 points with similar mean turn counts. These comparisons suggest that supervising authoring decisions helps shorten trajectories, while initial generation supervision contributes to final quality.

\subsection{Structure of the Authoring Process}
\label{sec:exp-process}

\begin{figure}[t]
\centering
\includegraphics[width=\columnwidth]{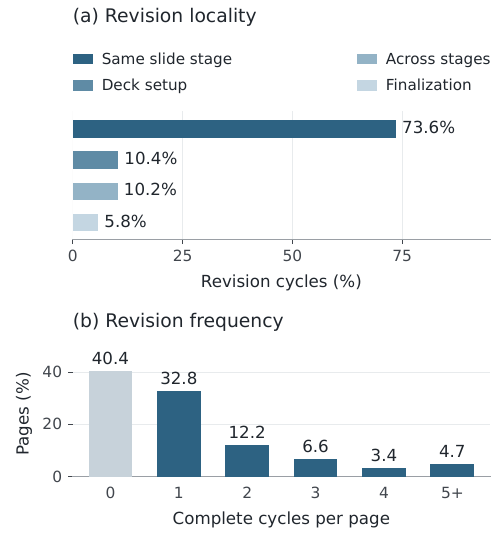}
\caption{Revision in 80 full OPSD trajectories. (a) Locations of 898 complete cycles. (b) Cycles across 716 page instances. A complete cycle is a successful edit followed by matching rendering and image inspection; zero denotes no complete cycle recorded.}
\label{fig:authoring-process}
\end{figure}

Revision is largely local to the current page: 73.6\% of complete cycles occur within one slide stage (Figure~\ref{fig:authoring-process}). Page instances with multiple complete cycles constitute 26.8\% of all page instances but account for 73.8\% of cycles assigned to pages. This concentration motivates using the HTML reached at the end of the same stage as context for earlier decisions, keeping the reference aligned with the page being developed.

\section{Related Work}
    \label{sec:related}
    
    \subsection{Presentation Generation}
    
    Automated presentation generation has followed several output routes, including
    image-based slides, editable slide files, and programmatic documents. Related work studies visual layout planning~\cite{feng2023layoutgpt,lin2023layoutprompter} and generation of web code from screenshots~\cite{si2025design2code}.
    Systems such as
    PPTAgent and AutoPresent generate structured slide artifacts and focus on content
    organization, layout, and visual quality \citep{pptagent2025,autopresent2025}.  More
    recent agentic systems generate HTML slides and use rendering or inspection during
    authoring.  DeepPresenter combines tool-mediated authoring with rendering and revision,
    while SlideRL formulates HTML slide generation as an environment-grounded reinforcement
    learning problem; AeSlides further explores verifiable rewards for aesthetic slide
    generation \citep{deeppresenter2026,sliderl2026,aeslides2026}.  Although these systems may
    use a browser or a renderer in the loop, their main targets remain the content and
    appearance of the resulting slide artifact, or its settled rendering.
    
    A related line moves beyond static slide artifacts toward animation and presentation
    delivery.  Animation Needs Attention studies temporal understanding of PowerPoint
    animations through language descriptions, animation specifications, and rendered videos
    \citep{animneedsattn2025}.  PresentAgent-2 generates research-grounded presentation videos
    with dynamic media and dialogue-oriented delivery modes \citep{presentagent2026}.
    DeepSlide addresses the broader preparation and delivery process, including narrative
    planning, attention augmentation, rehearsal, and a benchmark that separates artifact
    quality from delivery quality \citep{deepslide2026}.  These works establish that temporal
    delivery matters, but they target animation understanding, multimedia video delivery, or
    presentation pacing rather than a single executable HTML deck whose runtime states are
    part of the generation target.  LiveDeck instead treats the deck as a program with
    entry, ambient, and user-triggered behavior, and evaluates those properties from browser
    execution evidence.
    
    Browser agents combine reasoning and actions~\cite{yao2023react}, learn from web interaction traces~\cite{deng2023mind2web}, and use visual observations to navigate websites~\cite{he2024webvoyager}. WebArena and VisualWebArena evaluate task completion through interaction with functional websites~\cite{zhou2024webarena,koh2024visualwebarena}.
    
    \subsection{Code-Driven Dynamic Visual and Video Generation}
    
    Beyond static slides, a rapidly growing line of work treats executable code as a controllable representation for dynamic visual media. Early efforts synthesize or verify animation code for motion graphics and mathematical explanations~\cite{liu2025logomotion,ma2025mover,ku2025theoremexplainagent}. \textsc{Code2Video}~\cite{chen2026code2video} formulates educational video creation as a planner, coder, and critic loop writing executable Manim scripts with visual feedback, inspiring general-purpose code-to-video benchmarks that span HTML/CSS, SVG, Canvas, Three.js, and Remotion~\cite{chen2026code2videocompass,diao2026vibevideobench,frontiervideo2026}. As coding agents author visual programs through multi-turn editing and rendering cycles, recent work also addresses the resulting iteration overhead at the systems layer via exact frame reuse and blocking-aware scheduling~\cite{shen2026codereel}.
    
    \textbf{LiveDeck} shares this code-centric philosophy, using executable web programs for crisp typography, structured layouts, and programmable motion, while targeting interactive presentations along three axes. First, code-to-video pipelines focus on compiling programs into non-interactive videos (e.g., for narrated explainers and timeline editing), whereas LiveDeck generates interactive, multi-slide HTML decks supporting live presenter pacing and user-triggered interactions (\texttt{click}, \texttt{hover}, \texttt{drag}) alongside entry and ambient motion. Second, while code-to-video benchmarks evaluate rendered video frames or clips, LiveDeckBench actively dispatches user actions in headless Chromium to verify synchronized runtime state updates. Third, whereas recent code-to-video studies predominantly orchestrate proprietary frontier agents or accelerate rendering at inference time, LiveDeck trains a compact 9B open-weight agent from browser-feedback trajectories and applies stage-local OPSD to reduce authoring turns at the policy level.
    
    \subsection{Self-Distillation from Feedback}
    
    Knowledge distillation transfers teacher predictions to a student~\cite{hinton2015distilling,kim2016sequencekd}. On policy methods train on the student's own outputs~\cite{agarwal2024gkd,gu2024minillm}.
    
    Iterative refinement lets a model use feedback to improve its output during inference
    \citep{madaan2023selfrefine,shinn2023reflexion,gou2024critic}.  On-policy self-distillation uses additional context to
    improve the model itself.  Self-Distilled Reasoner conditions a model on a reference
    solution and distills its predictions into the same model without that reference,
    using trajectories sampled by the student \citep{zhao2026opsd}.  SDPO applies this idea
    to rich feedback from the environment, such as execution errors, by scoring the
    student's original response under the additional context \citep{huebotter2026sdpo}.
    In both cases, access to more information allows the current model to provide its
    own teaching signal. Execution feedback also supports code generation, verification, and debugging~\cite{le2022coderl,ni2023lever,chen2024selfdebug}.
    
    We apply this principle to presentation authoring, where feedback arrives over many
    rounds of writing, rendering, inspection, and revision.  Our reference is the HTML
    reached at the end of each authoring stage, obtained from the model's own completed
    rollout. We use this reference to supervise initial HTML generation and subsequent authoring decisions,
    including stages that need only inspection before advancing. The objective is to retain the benefit of browser feedback while reducing the repairs needed to produce the next deck.

    \section{Conclusion}
    \label{sec:conclusion}
    
    We presented LiveDeck, an agentic framework for dynamic HTML presentation generation. To address the scarcity of trajectories with browser feedback, we introduced LiveDeck-SFT-8k, enabling a compact 9B model to learn generation, revision, and progression through SFT. OPSD uses the HTML at the end of each stage to guide earlier authoring decisions, reducing mean authoring turns by 16.1\% while also improving final quality. To assess dynamic correctness, LiveDeckBench evaluates visual quality and runtime behavior against predefined requirements through browser execution, covering entry animations, ambient motion, and user interactions. 

\label{cvpr:main_text_end}
{
  \small
  \bibliographystyle{ieeenat_fullname}
  \bibliography{references}
}
\label{cvpr:main_end}
\clearpage
\setcounter{page}{1}
\maketitlesupplementary
\appendix

\section{Appendix}

\subsection{Request Synthesis Details}
\label{app:query-synthesis}

This section details the request synthesis pipeline in Section~\ref{sec:method-query}. The planner, writer, and reviewer all use a proprietary teacher model, prompted separately. The three prompts share the same definitions of behavior types, forbidden content, and the deliverable, so that the writer and the reviewer apply the same standard.

\paragraph{Sampling space.}
The six communication intents are Explain, Report, Persuade, Guide, Narrate, and Convene, each defined by the state of the audience after a successful presentation. The 20 scenarios under them range from classroom teaching and internal reporting to product launches, venue tours, annual reviews, and ceremonies. Each scenario specifies the speaker, the audience, and the setting, and carries a short guideline on which behaviors are appropriate in that setting. For example, dragging a timeline to compare quarters suits a business report, whereas a spinning logo does not. Scenarios are sampled with weights that decrease with how often they have already been drawn, and topics are drawn from a per-scenario pool without repetition within a batch. The level of detail is brief (one sentence), normal (two to three sentences), or detailed (a description of every page of a five to nine page deck). The required behavior is a single type or an interaction combined with entry or ambient behavior, sampled with scenario-dependent weights, and an interaction is assigned one gesture among click, hover, and drag.

\paragraph{Intent cards.}
An intent card contains the speaker, the audience and what they already know, the desired change in the audience, the stakes for the speaker, and the facts to be used. Facts are written only when the topic needs concrete numbers or names, and their number and length are bounded by the length of the final request so that the writer can include them verbatim. The behavior part names the content object, describes how it moves or responds, and states the one point it helps the audience understand; the object must be content such as data, a process, or a model, not decoration such as a logo or background particles. For detailed requests, the card also assigns one takeaway, the relevant facts, and the behavior to specific pages. Before output, the planner checks that the request is plausible, for instance that the audience has the authority to make the decision asked of them.

\paragraph{Writing constraints.}
The writer writes as the speaker typing a message, without numbered requirement lists or section headings. The request must describe a multi-page deck in which the behavior occupies one or a few pages. It must not contain implementation terms (e.g., Three.js, GSAP, canvas, CSS), color codes, font names, page-level layout or animation specifications, references to attachments or real data, audio, or scrolling pages. For revision, the writer receives the reviewer's feedback and may change only the wording, not the speaker, audience, goal, facts, or behavior object.

\paragraph{Rule-based checks.}
Requests that are too short to review are discarded. Requests with implementation terms or other forbidden content, references to attachments, length above 1.3 times the limit for their level of detail, or facts whose numbers do not appear in the text are returned to the writer. Detailed requests are also returned if they omit the total page count or use template lines such as ``Page 3:''.

\paragraph{Review criteria.}
The reviewer answers the ten questions in Table~\ref{tab:query-review}. A request passes when all answers are positive. It is returned for revision when the problem lies in wording, such as a vague behavior, a missing fact, or an exam-like tone, and rejected when the intent itself is implausible, such as a behavior that does not fit the scenario. Uncertain cases are revised rather than rejected. Detailed requests receive three additional questions: every planned page is kept in order, pages describe content rather than layout, and the behavior is the main subject of a specific page.

\begin{table}[t]
\centering
\small
\renewcommand{\arraystretch}{1.1}
\begin{tabularx}{\linewidth}{@{}l>{\raggedright\arraybackslash}X@{}}
\toprule
\textbf{Criterion} & \textbf{Question} \\
\midrule
Realistic & Is the request plausible for this speaker and audience? \\
Natural & Does it read like a message typed by a person? \\
Intent kept & Are the speaker, audience, goal, and topic those of the card? \\
Behavior present & Can every required behavior type be matched to a sentence? \\
Behavior grounded & Does the behavior act on content and fit the scenario? \\
Behavior specific & Is it clear what moves or is operated? \\
Facts present & Do all facts of the card appear in the request? \\
No leakage & Is it free of implementation terms and forbidden content? \\
Length & Is it within the length guideline? \\
Deck scope & Does it ask for a multi-page deck rather than a single slide? \\
\bottomrule
\end{tabularx}
\caption{Review criteria for synthesized requests.}
\label{tab:query-review}
\end{table}

\paragraph{Deduplication and balancing.}
Two requests are near duplicates when the Jaccard similarity of their content words (English words of at least four letters and Chinese character bigrams) is at least 0.30. Retained requests are selected in turn across behavior types and, within each type, across scenarios.

\paragraph{Ablation without intent cards.}
We run the pipeline twice on the same 30 sampled conditions. In the ablation, the writer receives only the scenario, topic, language, and length guideline. The reviewer still needs a card to apply the same criteria, so it receives a minimal card built from the sampled conditions without any planned content. Table~\ref{tab:query-ablation} reports the results. Statistics are computed over valid runs reaching the corresponding evaluation stage. Without intent cards, first drafts more often omit the required behavior or add interaction that was not asked for.

\begin{table}[t]
\centering
\small
\renewcommand{\arraystretch}{1.1}
\begin{tabularx}{\linewidth}{@{}>{\raggedright\arraybackslash}Xcc@{}}
\toprule
 & \textbf{Intent card} & \textbf{Topic only} \\
\midrule
First drafts passing review & 69.0\% & 46.7\% \\
Review rounds per request & 1.37 & 1.57 \\
Missing behavior flags & 0 & 10 \\
Requests with interaction (required / found) & 6 / 6 & 7 / 17 \\
\bottomrule
\end{tabularx}
\caption{Request synthesis with and without intent cards on the same 30 sampled conditions. Found interaction is judged by the reviewer.}
\label{tab:query-ablation}
\end{table}

\subsection{On-Policy Self-Distillation Details}
\label{app:opsd}
\paragraph{Process supervision.}
Process supervision, denoted by $P$, is one component of full OPSD in Section~\ref{sec:method-opsd}. With the stage-end HTML as additional context,
the teacher is instructed to check the available evidence, make necessary
edits, and finish the stage when its requirements are met. Local edits should
use the shortest text span that identifies the intended location uniquely
and replace only what needs to change. The reference guides these judgments;
it does not establish that an unobserved problem has occurred or that an
unperformed check has passed.

For stages with at least three completed revision cycles, the process prompt
puts greater emphasis on finishing, making one consolidated repair, or
performing the minimum remaining verification. A cycle requires a successful
edit, a fresh rendering of the affected page, and inspection of that rendering,
with no intervening edit. The stronger prompt applies only to responses after
the second completed cycle. Earlier responses retain the ordinary prompt.
This instruction changes teacher scoring during training; the inference
procedure remains the same.

Write $\mathcal M_k^P=C_k\cup E_k$ for the process targets, where $E_k$ contains the argument values
of successful revisions after the initial HTML write, and $C_k$ contains the
remaining supervised tokens, including analysis and tool selection. An edit
is successful here if the tool executes it successfully; this does not by
itself certify the resulting page's quality. When both regions are nonempty,
a stage receives unnormalized weight $0.50$ for $C_k$ and $0.75$ for $E_k$.
When only one region is nonempty, it receives weight $1$.
Let $N_P$ be the number of stages with process targets and $K$ the number
with both regions nonempty. The normalizer is $Z_P=N_P+0.25K$.
Control tokens share their stage's weight uniformly:
\[
 w_{k,u}=
 \begin{cases}
  0.50/(Z_P|C_k|), & u\in C_k,\ E_k\ne\emptyset,\\
  1/(Z_P|C_k|), & u\in C_k,\ E_k=\emptyset.
 \end{cases}
\]
For an edit action $j$ with $L_{k,j}$ argument tokens, each such token has weight
\[
 w_{k,u}=\frac{0.75}{Z_P}\,
 \frac{\sqrt{L_{k,j}}}{\sum_i\sqrt{L_{k,i}}}\,
 \frac{1}{L_{k,j}},\qquad u\in E_{k,j}.
\]
The sum over $i$ includes the successful edits in stage $k$.
If $C_k$ is empty, the coefficient $0.75$ is replaced by $1$.
Thus longer edits receive more weight without their contribution growing
linearly with code length. Each nonempty process objective has total weight
one per trajectory, and $W_{\mathcal B}$ sums these weights over the batch.

The process target extends through the non-HTML portion of the next eligible
stage's first response. It does not extend into the final deck review, which
is excluded from the distillation targets. Failed edit actions are excluded
in full, while the analysis preceding them and the recovery following them
remain eligible. The 64 token candidates at each position are selected by
the policy used for the rollout and held fixed during the update. The student
and teacher each assign the remaining vocabulary probability to a single tail
outcome, without renormalizing the selected tokens alone. The same
approximation is used for the initial-HTML target described below.

\paragraph{Initial HTML supervision.}
Full OPSD combines supervision of the initial HTML, denoted by $H$, with process supervision.
The initial-write prompt uses the same stage-end HTML reference.
The teacher is instructed to respect the current tool call and to use only
code dependencies already present or defined within the new HTML.
Let $M_k^H$ denote the token positions in the HTML payload of stage $k$'s
first successful structural or page-level write.
We assign each supervised HTML stage equal weight and average over its
HTML tokens. For a trajectory with $N_H$ such stages, this gives
\[
 w^H_{k,u}=\frac{1}{N_H|M_k^H|},\qquad u\in M_k^H.
\]
The counts $N_H$ and $N_P$ can differ, since a stage may have an initial
HTML write but no subsequent process target.

For full OPSD ($H+P$), we combine the initial HTML weights $w^H_{k,u}$ with the process
weights $\lambda w_{k,u}$, using $\lambda=1$.
Each nonempty objective has total weight one per trajectory before applying
$\lambda$. The batch normalizer $W_{\mathcal B}$ sums the active weights
after applying $\lambda$; when both objectives are present in every
trajectory, $W_{\mathcal B}=(1+\lambda)|\mathcal B|$.
An empty objective contributes zero weight.

\subsection{First-Pass Completeness after OPSD}
\label{app:opsd-qualitative}

A case study of authoring trajectories shows that OPSD makes the model get each
page right on its first attempt, so that pages reach their final state with little
or no repair. We illustrate this with a pair of trajectories in which two
checkpoints fine-tuned by us from the same \modelQwenSFT{} initialization author the
same request, one with trajectory SFT alone and one trained further with OPSD. 

The request asks for an eleven-page lesson on the SSS, SAS, and ASA criteria for
triangle congruence. Both models complete it; Table~\ref{tab:opsd-case} summarizes
the two trajectories.

\par\medskip
\noindent\begin{minipage}{\columnwidth}
\centering
\small
\renewcommand{\arraystretch}{1.1}
\begin{tabularx}{\linewidth}{@{}>{\raggedright\arraybackslash}Xcc@{}}
\toprule
 & \textbf{SFT} & \textbf{+ OPSD} \\
\midrule
Pages accepted as first written & 6 of 11 & 9 of 11 \\
Turns spent on the cover page & 102 & 6 \\
Repair cycles on the cover page & 20 & 0 \\
Total authoring turns & 146 & 48 \\
\bottomrule
\end{tabularx}
\captionsetup{hypcap=false}
\captionof{table}{Two trajectories for the same triangle-congruence request.}
\label{tab:opsd-case}
\end{minipage}
\par\medskip

The cover carries the signature figure of the deck, two overlapping triangles drawn
in SVG. The SFT model's version renders clipped, and the model spends 102 turns on
that single page: it moves repeatedly between hypotheses about the \texttt{viewBox},
the CSS width of the container, and \texttt{overflow}, inserts a temporary border to
locate the container, re-reads the stylesheet it has just written, and issues one
edit whose anchor text no longer exists. The page is settled only after the figure is
rebuilt with absolutely positioned elements.

After OPSD, the same figure renders correctly as first written, and the page is
accepted after a single render and inspection. The dimensions of the SVG viewport,
its container, and the overflow behavior are mutually consistent in the first
attempt, so the search that consumed the SFT trajectory never begins. This is what
the initial-write objective supervises: because the teacher conditions on the HTML as
it stands at the end of the stage, the implementation the SFT model reached only
after repair becomes the student's target for its first attempt. Avoiding repair does
not come at the cost of the result: as reported in Section~\ref{sec:exp-main}, full
OPSD improves all four quality dimensions over its SFT initialization.

\subsection{Experimental Protocol}
\label{app:experimental-protocol}

All artifacts from the external models and the 9B checkpoints are evaluated on the same 80 request texts against the same precomputed requirement lists. They are scored with one evaluation implementation and rubric, using \modelGeminiFlash{} at temperature zero, and every reported mean covers all 80 requests.

For the external models, the maximum output length per turn is 40,960 tokens, and the authoring harness imposes no turn limit.

The open-weight Qwen models use a 256K-token context window, and all other external models use a 1M-token window. The authoring agent receives a reminder when it has used 70\% of its context window.

Anthropic models use adaptive thinking at high effort, and \modelGPT{} uses the Responses API at high reasoning effort. The remaining endpoints are configured with temperature 0.6, top-$p$ 0.95, and top-$k$ 20 where supported.

All OPSD variants start from the same \modelQwenSFT{} SFT checkpoint and use the supervision targets described in Appendix~\ref{app:opsd}.
Full OPSD combines supervision of the initial HTML with process supervision. The ablations remove initial generation supervision, process supervision, or decision supervision.
Active weights retain the normalization described in Appendix~\ref{app:opsd}.
The main OPSD result and all three supervision ablations are reported at update 30.
No separate validation run was used for checkpoint selection. The 828 OPSD training requests have no exact text overlap
with the 80 benchmark requests, either before or after whitespace normalization.

The SFT checkpoint and all OPSD checkpoints are evaluated with temperature 0.3, at most
40,960 output tokens per turn, a 262,144-token context, and a limit of 200 authoring
turns per generation run. For each request, we evaluate one completed deck selected
without using benchmark scores. Turns reports the number of model responses within
the evaluated trajectory, conditional on completion.

\subsection{Tool Mediated Authoring}
\label{app:task-learning}

\begin{table*}[t]
\caption{Tools used to generate training trajectories.}
\label{tab:tools}
\centering
\small
\renewcommand{\arraystretch}{1.12}
\setlength{\tabcolsep}{2.5pt}
\begin{tabular*}{\linewidth}{@{\extracolsep{\fill}}lll@{}}
\hline
\textbf{Tool} & \textbf{Description} & \textbf{Arguments} \\
\hline
\textsc{ReadFile} & Read a text file or directory & Path + Offset + Limit \\
\textsc{WriteFile} & Write a complete file & Path + Content \\
\textsc{Edit} & Replace an exact text span & Path + Old + New + ReplaceAll \\
\textsc{Bash} & Run shell commands and render decks & Command \\
\textsc{VisionAnalyze} & Return a local image for inspection & Path + Prompt \\
\textsc{WebSearch} & Search the web & Query + Limit \\
\textsc{WebFetch} & Read web page text & URL + CharLimit \\
\textsc{ImageGenerate} & Generate an image asset & Prompt + AspectRatio + OutPath \\
\hline
\end{tabular*}
\end{table*}

To generate training trajectories, the authoring model operates in a tool environment
\[
\mathcal E=(\mathcal S,\mathcal A,\mathcal O,P,s_0),
\qquad s_t=(F_t,R_t),
\]
where $F_t$ is the current workspace snapshot and $R_t$ contains the available rendering and
inspection artifacts. The tool set is $\mathcal A=\{t_k\}_{k=1}^{8}$. The eight tools and
their roles are summarized in Table~\ref{tab:tools}.

Each action consists of a tool name and arguments that follow its schema:
\[
\begin{aligned}
a_t&=(k_t,z_t),\quad k_t\in\mathcal A,\\
(s_{t+1},o_t)&\sim P(\cdot\mid s_t,a_t).
\end{aligned}
\]
The observation $o_t$ may be text, an image, render metadata, or an error message.

The model conditions its next decision on the request and the interaction history,
\[
\begin{aligned}
h_t&=(q,a_{<t},o_{<t}),\\
a_t&\sim\pi_\theta(\cdot\mid h_t,\mathcal A).
\end{aligned}
\]
This produces an interleaved trajectory
\[
\tau=(s_0,a_1,o_1,s_1,\ldots,a_T,o_T,s_T),
\]
which ends with a textual response or a runtime budget limit. If one model turn emits several
tool calls, we record them in their execution order. The final deck associated with the
trajectory is the workspace file $D_\tau=F_T[\texttt{deck.html}]$. Section~\ref{sec:method}
describes how these trajectories are collected and used for learning.

\subsection{Benchmark Details}
\label{app:bench-details}

\paragraph{Request construction.}
Each of the 20 scenarios specifies a speaker, an audience, a setting, and a communicative goal. For each scenario and language, \modelGPT{} and \modelGeminiPro{} each produce four topic cards containing a concrete topic, factual anchors, and reference sources.

\modelOpus{} selects two cards and writes each into a final request containing the scenario, a numbered page outline, and visual direction. The final 80 requests are balanced between English and Chinese, and all of them were reviewed by a human author.

Of the 546 behavior requirements, 409 involve a viewer action and 137 specify staged or continuous motion during playback (Table~\ref{tab:livedeck-statistics}).

\par\medskip
\noindent\begin{minipage}{\columnwidth}
\centering
\small
\begin{tabular*}{\linewidth}{@{\extracolsep{\fill}}lr@{\hspace{1em}}lr@{}}
\toprule
Benchmark coverage & Count & Behavior trigger & Count \\
\midrule
Requests & 80 & Click & 119 \\
\quad English / Chinese & 40 / 40 & Hover & 81 \\
Scenarios & 20 & Slider & 71 \\
Communicative intents & 6 & Auto-staged & 70 \\
Requested slides & 716 & While active & 67 \\
Content requirements & 1,604 & Manual step & 66 \\
Behavior requirements & 546 & Drag & 61 \\
 & & Mouse move & 11 \\
\bottomrule
\end{tabular*}
\captionsetup{hypcap=false}
\captionof{table}{LiveDeckBench statistics.}
\label{tab:livedeck-statistics}
\end{minipage}

\paragraph{Example request.}
The following excerpts come from the English Kilimanjaro request described in Section~\ref{sec:bench-queries}; [\ldots] marks omitted text.

\begin{quote}
\small
I am the lead mountain guide running the pre-climb hotel briefing in Moshi the evening before my clients start the Machame Route on Kilimanjaro, and I want a single self-contained HTML presentation of exactly 10 pages that they can watch on the room screen and understand at a glance. The goal is that everyone leaves the briefing understanding how much altitude we gain each day, where we rest, and why we deliberately climb high and sleep low to support acclimatization [\ldots]

1. Page 1 \textbar{} Cover / Opening: Use ``Climb High, Sleep Low'' as the title with the subtitle ``Machame Route --- a seven-day acclimatization plan,'' and name this as the pre-climb briefing in Moshi; let a single elevation profile line sketch itself gently across the base, then the title and line hold still.

[\ldots]

4. Page 4 \textbar{} Day 3, [\ldots] Advance a visible Next control through this day step by step; each step moves the marker's altitude, updates the running exposure note, and re-states the low sleeping target together, so trekkers see that the day's peak is far above where we actually rest.
\end{quote}

\paragraph{Compiled requirements.}
Each extracted requirement keeps the request span it is derived from and the page it belongs to. In the example above, the cover description yields a content requirement that page 1 show the requested title and subtitle, while Page 4 yields a behavior requirement that each press of Next moves the altitude marker, updates the exposure note, and restates the planned sleeping altitude.

\paragraph{Execution capture.}
Decks are executed in a pinned version of headless Chromium at $1280\times720$, with recordings at six frames per second. For each page, the evaluator captures a settled screenshot, a four-second entry recording, and an ambient recording after entry animations complete.

\paragraph{Interaction targets.}
Requested interactions are performed as real clicks, hovers, and drags through Playwright. Because models given the same request often build a control from different elements and place it differently, targets are located on the open page using DOM properties, element semantics, and hit testing. Ambiguous targets are resolved by a bounded \modelGeminiFlash{} locator that is separate from the scoring judge.

\paragraph{Response detection.}
Many decks keep continuous background motion running, such as a particle field or a drifting background, so a page can change without any input. Before each action, the evaluator estimates a no-input motion baseline, and a response is counted only when the change clearly exceeds this baseline, is localized to the target, and is accompanied by a state or text change.

\paragraph{Judge criteria and evidence.}
Each judge call returns a binary decision for every criterion, together with a citation of the supporting evidence and a short reason. The scoring program then computes parent and dimension scores as described in the score aggregation paragraph below.

Content is judged page by page against the frozen content requirements of that page. A requirement passes when its key facts, values, and relationships are correct, visible, and complete.

Visual quality is checked on every page with six criteria: all content lies within the slide boundaries, elements are free of occlusion, text is readable, composition and whitespace are balanced, alignment and spacing are consistent, and the page shows clear visual hierarchy and finish. Domain alignment adds three deck-level criteria: the deck serves its audience and intended outcome, fits the scenario and register, and remains coherent across the whole deck.

Entry is judged from the entry recording and terminal screenshot of each page. Its three criteria are that the main content enters and remains on the page, that content arrives in at least two discernible moments, and that the page ends in a stable, readable state.

Behavior is judged per requirement from the recording, screenshots before, during, and after each action, and the action records. Its four criteria are correct delivery of the trigger and action, the expected visible target state, semantically appropriate feedback, and complete, synchronized updates; continuous motion is judged from the full video of a fresh browser session.

\paragraph{Score aggregation.}
Criteria are grouped under parents. Each page is a parent for Content, Visual, and Entry, with the page's content requirements, visual checks, and entry checks as its respective criteria. Each behavior requirement is a parent for Behavior, and the deck is the parent for domain alignment.

A parent with $n_{\mathrm{fail}}$ failed criteria scores
\begin{equation}
\label{eq:parent}
p(n_{\mathrm{fail}})=
\begin{cases}
1, & n_{\mathrm{fail}}=0,\\
0.5, & n_{\mathrm{fail}}=1,\\
0, & n_{\mathrm{fail}}\geq2.
\end{cases}
\end{equation}

The four normalized dimension scores are
\begin{equation}
\label{eq:dims}
\begin{aligned}
C &= \operatorname{Avg}(p^{\mathrm{cont}}),\\
B &= \operatorname{Avg}(p^{\mathrm{behav}}),\\
V &= 0.9\operatorname{Avg}(p^{\mathrm{vis}})
     +0.1p^{\mathrm{domain}},\\
E &= \operatorname{Avg}(p^{\mathrm{entry}}),
\end{aligned}
\end{equation}

where $p^{\mathrm{cont}}$, $p^{\mathrm{vis}}$, and $p^{\mathrm{entry}}$ are page scores and $p^{\mathrm{behav}}$ is the score of one behavior requirement. $\operatorname{Avg}$ averages over the pages or behavior requirements of a deck, and $p^{\mathrm{domain}}$ is the deck-level domain-alignment score. Static quality, dynamic quality, and Total then follow Eqs.~\ref{eq:quality} and~\ref{eq:total}.

\subsection{Human Evaluation Agreement}
\label{app:human-agreement}
We selected one query from each of the 20 scenarios, 10 in Chinese and 10 in English, and paired each query with decks from two different models among Claude Opus 4.8, GPT-5.6-Sol, Qwen3.5-397B-A17B, and Qwen3.5-9B base. Each model contributes 10 of these 40 decks, 5 in Chinese and 5 in English. Two human reviewers scored each deck, for 80 reviews in total. Reviewers inspected the live HTML and applied the same binary rubric as the benchmark.

Human annotators achieved 93.83\% agreement across 5,280 scoring items with Krippendorff's $\alpha$ of 0.808. Human--benchmark agreement reached 96.12\% across 10,560 comparisons with Cohen's $\kappa$ of 0.878 as reported in Table~\ref{tab:human-agreement}.

At the deck level, we recompute the Total separately from each review's labels with the benchmark's scoring rules, average the two Totals of each deck, and compare this average with the benchmark Total. Across the 40 decks, Spearman's $\rho$ is 0.935 and the mean absolute error is 5.67 points on the 0--100 scale. 

\par\medskip
\noindent\begin{minipage}{\columnwidth}
\centering
\footnotesize
\setlength{\tabcolsep}{2pt}
\renewcommand{\arraystretch}{1.1}
\begin{tabular}{l r rr rr}
\toprule
& & \multicolumn{2}{c}{Human--human} & \multicolumn{2}{c}{Human--benchmark} \\
\cmidrule(lr){3-4}\cmidrule(lr){5-6}
Criterion group & Items & Agreement & $\alpha$ & Agreement & $\kappa$ \\
\midrule
Content & 880 & 96.02\% & 0.840 & 97.90\% & 0.914 \\
Visual (page) & 2,160 & 93.56\% & 0.770 & 95.72\% & 0.839 \\
Visual (domain, deck) & 120 & 94.17\% & 0.602 & 97.08\% & 0.759 \\
Entry & 1,080 & 93.61\% & 0.774 & 95.69\% & 0.849 \\
Behavior & 1,040 & 92.69\% & 0.843 & 95.77\% & 0.910 \\
\midrule
Overall & 5,280 & 93.83\% & 0.808 & 96.12\% & 0.878 \\
\bottomrule
\end{tabular}
\captionsetup{hypcap=false}
\captionof{table}{Item-level agreement by criterion group on 40 decks with 80 reviews.}
\label{tab:human-agreement}
\end{minipage}

\raggedbottom
\subsection{Qualitative Case Studies}
\label{app:qualitative-examples}

\paragraph{A crossing briefing before and after fine-tuning.}
In the Holy Island briefing, Qwen3.5-9B Base gives a crossing recommendation for the selected arrival time. The fine-tuned 9B model shows Go, Shorten, and Cancel beside a tide curve with the closing interval shaded (Figure~\ref{fig:aurora-journal}).

\par\smallskip\noindent\begin{minipage}{\columnwidth}
  \centering
  \includegraphics[width=\linewidth]{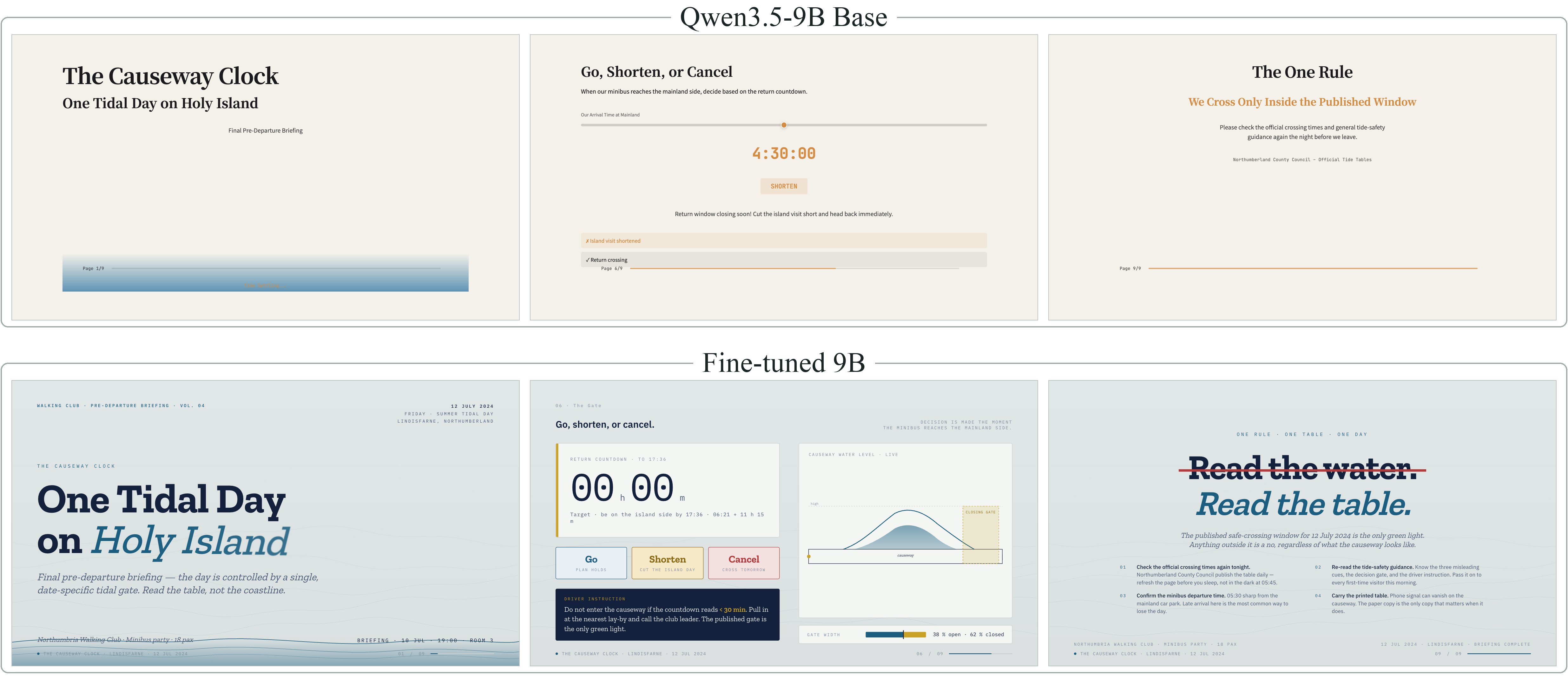}
  \captionsetup{hypcap=false}
  \captionof{figure}{Opening, decision, and final safety slides from the two 9B models for the same Holy Island crossing brief.}
  \label{fig:aurora-journal}
\end{minipage}\par

\paragraph{Static and interactive pinhole diagrams.}
\label{app:packet-routing}
A fixed ray diagram shows how a pinhole forms an inverted image. In LiveDeck, moving the pointer changes the subject's distance and height, and the rays and projected image update together (Figure~\ref{fig:pinhole}).

\par\smallskip\noindent\begin{minipage}{\columnwidth}
  \centering
  \includegraphics[width=\linewidth]{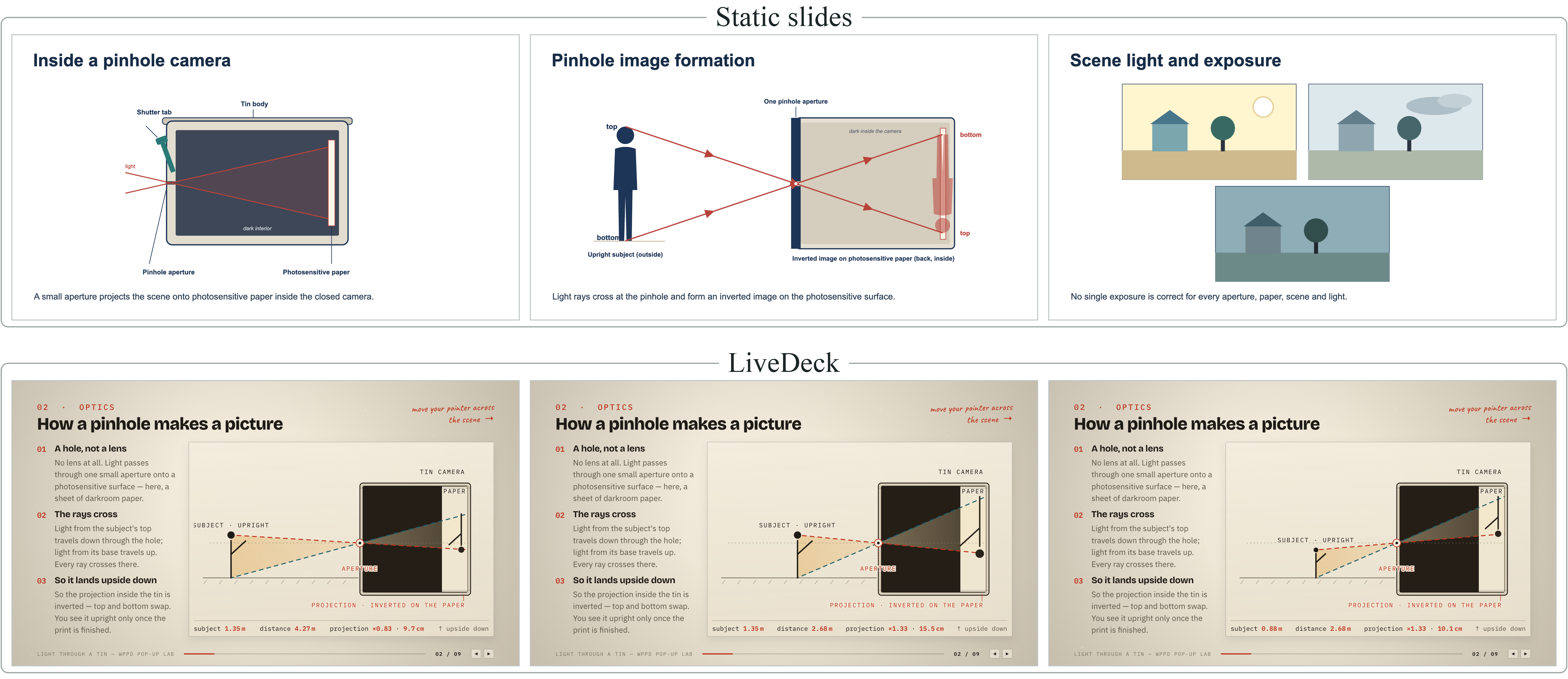}
  \captionsetup{hypcap=false}
  \captionof{figure}{Static pinhole workshop slides and three states of the same interactive LiveDeck diagram.}
  \label{fig:pinhole}
\end{minipage}\par

\end{document}